\documentclass[11pt,letterpaper]{article}
\usepackage[margin=1in,top=.93in,bottom=.96in,headheight=15pt]{geometry}
\usepackage{amsmath,amssymb,booktabs,graphicx,xcolor,fancyhdr}
\usepackage{tikz,array}
\usetikzlibrary{arrows.meta}
\usepackage[hyperfootnotes=false,colorlinks=true,allcolors=teal]{hyperref}
\definecolor{ink}{HTML}{173D56}
\definecolor{ocean}{HTML}{126967}
\newcommand{\head}[1]{\par\smallskip\noindent\textbf{#1.}\enspace}
\hypersetup{pdftitle={Beyond Semantic Relevance: Constraint-Aware Reranking for Industrial Product Matching}}
\hypersetup{pdfauthor={Jiayi He, Yuanfang Ren, Zhenhao Li, Chenguang Li, Yuchen Wang}}
\definecolor{copper}{HTML}{9D4920}
\definecolor{fog}{HTML}{F1F5F7}
\definecolor{slate}{HTML}{415565}
\tikzset{paper/.style={x=1pt,y=-1pt,every node/.style={align=center,font=\sffamily\footnotesize,inner sep=0pt,outer sep=0pt,text=ink}},
box/.style={draw=ink!40,fill=fog,line width=.55pt},
accentbox/.style={draw=ocean!70,fill=ocean!6,line width=.6pt},
lineflow/.style={draw=ink!72,line width=.8pt,-{Stealth[length=4pt,width=4pt]}},
sectiontag/.style={font=\sffamily\bfseries\scriptsize,text=ocean},
boxtitle/.style={font=\sffamily\bfseries\small,text=ink}}

\newcounter{procedure}
\newcommand{\algpurpose}[1]{\hfill{\sffamily\footnotesize\color{ocean}#1}}
\newenvironment{procedure}[3]{\par\medskip\noindent\begin{minipage}{\linewidth}\refstepcounter{procedure}\label{#1}\color{ink}\hrule height 1pt\vspace{4pt}\textbf{Algorithm \theprocedure\quad #2}\algpurpose{#3}\par\vspace{3pt}\hrule\vspace{4pt}\color{black}\small\setlength{\parskip}{2pt}}{\vspace{4pt}\hrule\end{minipage}\par\medskip}
\newcommand{\stepcode}[2]{\par\noindent\makebox[18pt][r]{\color{ocean}\scriptsize\sffamily #1}\hspace{10pt}#2}
\newcommand{\compacttable}{\centering\small\renewcommand{\arraystretch}{1.17}\setlength{\tabcolsep}{5pt}}

\begin{document}
\thispagestyle{plain}
\begin{center}
{\LARGE\bfseries\color{ink} Beyond Semantic Relevance: Constraint-Aware Reranking for Industrial Product Matching\par}
\medskip
{\bfseries Jiayi He\textsuperscript{*}\quad Yuanfang Ren\quad Zhenhao Li\quad Chenguang Li\quad Yuchen Wang\par}
{\small JD Industrial\par}
\end{center}
\begingroup
\renewcommand{\thefootnote}{\textasteriskcentered}
\footnotetext{\fontsize{8.5pt}{10pt}\selectfont\raggedright \textbf{Corresponding author: Jiayi He} (\href{mailto:hejiayi.27@jd.com}{\textcolor{black}{\texttt{hejiayi.27@jd.com}}}).}
\endgroup
\begin{abstract}
Industrial procurement often hinges on a single character in a model code. A semantic ranker may overlook that character, while an extraction error can lead a rule to reject a suitable product. We study how to reduce specification conflicts while retaining eligible offers in business-to-business product search. Our deployed system pairs a MacBERT ranker with a rule engine built on Google's Common Expression Language. In the reward-based refinement of MacBERT, only 129 of 13,351 groups yielded different rewards across sampled orderings. We examine the complementary evidence supplied by typed attribute comparisons. We weight each conflict by its estimated probability of confirmation and derive a decision margin that accounts for shared uncertainty across candidates. In a paired replay, two extraction configurations agreed on only eight of 35 distinct reversals in rule decisions. Among 1,180 lists with a unique semantic leader, a hypothetical score penalty of 0.01 on that leader changed the winner in 39.3\% of cases. These findings motivate a ranking policy that weighs the reliability of a conflict against the score gap between competing offers.

\end{abstract}
\section{Introduction}
A buyer requests a Schneider Electric E9 2P 63A circuit breaker. An E9 3P 63A offer agrees on the manufacturer, series and rated current. One character changes the pole count, a specification that can disqualify the offer. Now suppose that the seller supplies the requested breaker but the extraction system drops the token ``2P.'' A filter that requires an exact match on every field rejects both offers. A buyer reviewing them would have a reason to reject the first and a reason to inspect the second.

This distinction matters in business-to-business (B2B) search. A procurement team may submit hundreds of lines from a bill of materials in a single batch. An enterprise code can stand for a complete part description in one template and identify a family of products in another. Suppliers often list several variants under a shared title. The buyer, however, orders one particular variant. A relevant product family can therefore appear at rank one even when the offer selected for purchase violates a mandatory specification.

We study ranking after retrieval. For a given procurement line and its candidate offers, we ask \emph{how can a ranker use uncertain attribute evidence to reduce specification conflicts while preserving eligible offers?} The distinction between a conflict and a failed check links three challenges that arise at different points in the system.

\head{Sparse supervision for fine distinctions} The long tail of combinations of brands, part codes and parameters makes feedback on any one variant scarce. An ordering of unrelated items can earn a high ranking reward without resolving which of two adjacent part numbers a buyer needs. We examine the frequency with which sampled permutations provide distinct rewards during training.

\head{Ambiguous attribute evidence} A brand alias can hide agreement, whereas a shared number can hide incompatible units or qualifiers. Even a correctly parsed value may belong to another variant. An effective comparison must identify both what a value means and which offer it describes.

\head{Decisions under shared uncertainty} A discrepancy matters most when the competing scores are close. If both candidates carry the same uncertain brand flag, the error in estimating that flag affects their scores together. Independent error bounds can obscure a decisive difference on another attribute.

Our system at JD Industrial uses a MacBERT cross-encoder and a rule engine built on Google's Common Expression Language (CEL). Both components operate in production. The cross-encoder learns how candidates compare within a request. The engine records which specifications agree, which conflict and where evidence is incomplete. We use these records to formulate a ranking policy whose decisions can be traced back to specific requirements.

\head{Contributions} We make three contributions to industrial product ranking.
\begin{enumerate}\setlength{\itemsep}{3pt}
\item We characterize how a three-stage MacBERT training procedure learns from industrial candidate lists. A controlled comparison of supervised and reward-based refinement separates gains over the initial ranker from differences between continuation objectives.
\item We present a typed rule engine that retains attribute-level reasons for a decision. Replaying identical inputs across extractors reveals how often the reason for a reversal changes even when the final flag agrees.
\item We derive a reliability-weighted ranking rule and a closed-form condition for promoting a challenger under shared uncertainty. We quantify the opportunities for reordering by linking shortlist membership to paired preferences and examining score gaps on retained products.
\end{enumerate}

\section{Related Work}
\subsection{Product search and requirement matching}
The Shopping Queries benchmark distinguishes exact matches, substitutes, complements and irrelevant products~\cite{esci}. These distinctions are particularly important in procurement. A replacement nozzle can be highly relevant to a query for a welding torch and still fail to supply the requested item. Within a product family, the error can be subtler. Two models in the same series can differ on just one specification, leaving most of their descriptions identical.

Koushik et al.~\cite{koushik2026} augment product search data with structured attributes and reviewed explanations. REAlign~\cite{realign} links individual requirements to evidence and uses requirement-aware rewards to optimize list utility. The relationship between a requirement and its supporting text also matters at inference time. For example, a voltage in a family title and the same voltage in a selected option give different grounds for changing the order. We study how a ranking decision changes as the reliability assigned to such evidence varies, holding the semantic scores and flags fixed.

\subsection{Learning and evaluating candidate orderings}
Listwise learning couples the supervision of products that compete for the same request~\cite{listnet}. In industrial click prediction, He et al.~\cite{he2026listwise} examine how to preserve this information under streaming shuffles. REARANK~\cite{rearank} trains a language model to reason about document order through reinforcement learning. Our scorer uses a Chinese MacBERT encoder~\cite{mac} and learns a distribution over permutations during refinement with group relative policy optimization (GRPO)~\cite{grpo}. The sampled rewards provide a direct diagnostic of the relative signal available to the optimizer. Several different permutations may have the same utility when their items share grades.

List evaluation adds a second source of variation. An automated judge may change its preference when presentation order changes~\cite{judge}. JEV-as-a-Judge~\cite{li2026jevjudge} studies a decision-only evaluator that returns verdicts and label probabilities, and examines confidence-based escalation for uncertain cases. We use JEV for end-to-end GBS evaluation, with human spot checks of sampled judgments. We compare lists in both orders and retain disagreements. We also distinguish a preference for a different arrangement of available offers from a preference for an offer that appears in only one shortlist. This distinction determines which changes a ranker can reproduce on a fixed candidate set.

\subsection{Attribute normalization and uncertainty}
Brinkmann et al.~\cite{pave} study language models for extracting and normalizing product attributes. TACLR~\cite{taclr} identifies values by retrieving normalized candidates from product profiles. Such normalization resolves surface differences such as the use of volts and kilovolts. A separate question concerns attribution. A listing may give a voltage for a compatible device, for a second option or for the unit being sold. We retain the source and scope of a value through the comparison step.

Calibration relates predicted confidence to observed correctness~\cite{guo}. In our application, the target event is confirmation of a specific contradiction by a reviewer. An estimate can be shared by many candidates when an extractor or alias table supplies the same type of evidence. Section~\ref{sec:margin} exploits this sharing to determine how much uncertainty survives a pairwise comparison.

\section{Ranking Industrial Products with MacBERT and Attribute Rules}
\subsection{The ranking decision}
For each procurement line $q$, let $C_q$ be the retained candidate offers and let $s(q,d)$ be the semantic score of offer $d$. The intervention selects a permutation of $C_q$. An empty set stays empty. The same request can yield different candidate sets across systems, so we record the set available at the time of each decision. Appendix~\ref{sec:pipeline} places this intervention within the full matching pipeline.

\begin{figure}[htbp]
\centering
\begin{tikzpicture}[
  x=1pt,y=-1pt, every node/.style={inner sep=0pt,outer sep=0pt,
    font=\sffamily\footnotesize,align=center},
  heading/.style={font=\sffamily\bfseries\small,text=ink},
  link/.style={draw=ink!80,line width=.8pt,-{Stealth[length=4.3pt,width=4.5pt]}},
  panel/.style={draw=ink!45,line width=.55pt,fill=ink!3},
  decision/.style={draw=ocean!65,line width=.65pt,fill=ocean!4}]
\draw[panel] (0,0) rectangle (148,62);
\draw[panel] (158,0) rectangle (306,62);
\draw[panel] (316,0) rectangle (464,62);
\node[heading] at (74,12) {MacBERT ranking};
\node at (74,31) {The cross-encoder ranks $a$\\ahead of $d$ by};
\node at (74,51) {$s_a-s_d=0.08$};
\node[heading] at (232,12) {CEL rule trace};
\node at (232,37) {Both offers share a brand flag.\\Only $a$ has a voltage flag\\with unit cost.};
\node[heading] at (390,12) {Calibration by source};
\node at (390,31) {Estimate the probability of\\confirming the voltage flag.};
\node at (390,51) {$\hat r=0.5,\quad r\in[0.1,0.9]$};
\foreach \x in {74,232,390} \draw[link] (\x,62) -- (\x,78);
\draw[draw=ink,line width=.75pt,fill=ink!6] (0,79) rectangle (464,139);
\node[heading] at (232,91) {Adjust each score by the expected cost of flagged conflicts};
\node[font=\normalsize] at (232,109) {$u(q,d)=s(q,d)-\lambda\sum_i w_i\,b_i(q,d)\,r_i(q,d)$};
\node at (232,127) {The shared brand penalty cancels. With $\lambda=0.2$, the advantage of $d$ over $a$ is $0.2r-0.08$.};
\foreach \x in {113,351} \draw[link] (\x,139) -- (\x,155);
\draw[decision] (0,156) rectangle (226,226);
\draw[decision] (238,156) rectangle (464,226);
\node[heading,text=ocean] at (113,168) {Point policy};
\node at (113,183) {Rank by the estimated adjusted score.};
\node at (113,199) {$0.2\times0.5-0.08=+0.02$};
\node[heading] at (113,215) {Promote $d$};
\node[heading,text=ocean] at (351,168) {Conservative policy};
\node at (351,183) {Require a positive worst-case advantage.};
\node at (351,199) {$0.2\times0.1-0.08=-0.06$};
\node[heading] at (351,215) {Keep $a$ first};
\end{tikzpicture}
\caption{Combining semantic scores and rule evidence for two illustrative offers. The estimated voltage penalty exceeds the semantic gap, but the smallest plausible penalty does not.}
\label{fig:framework}
\end{figure}
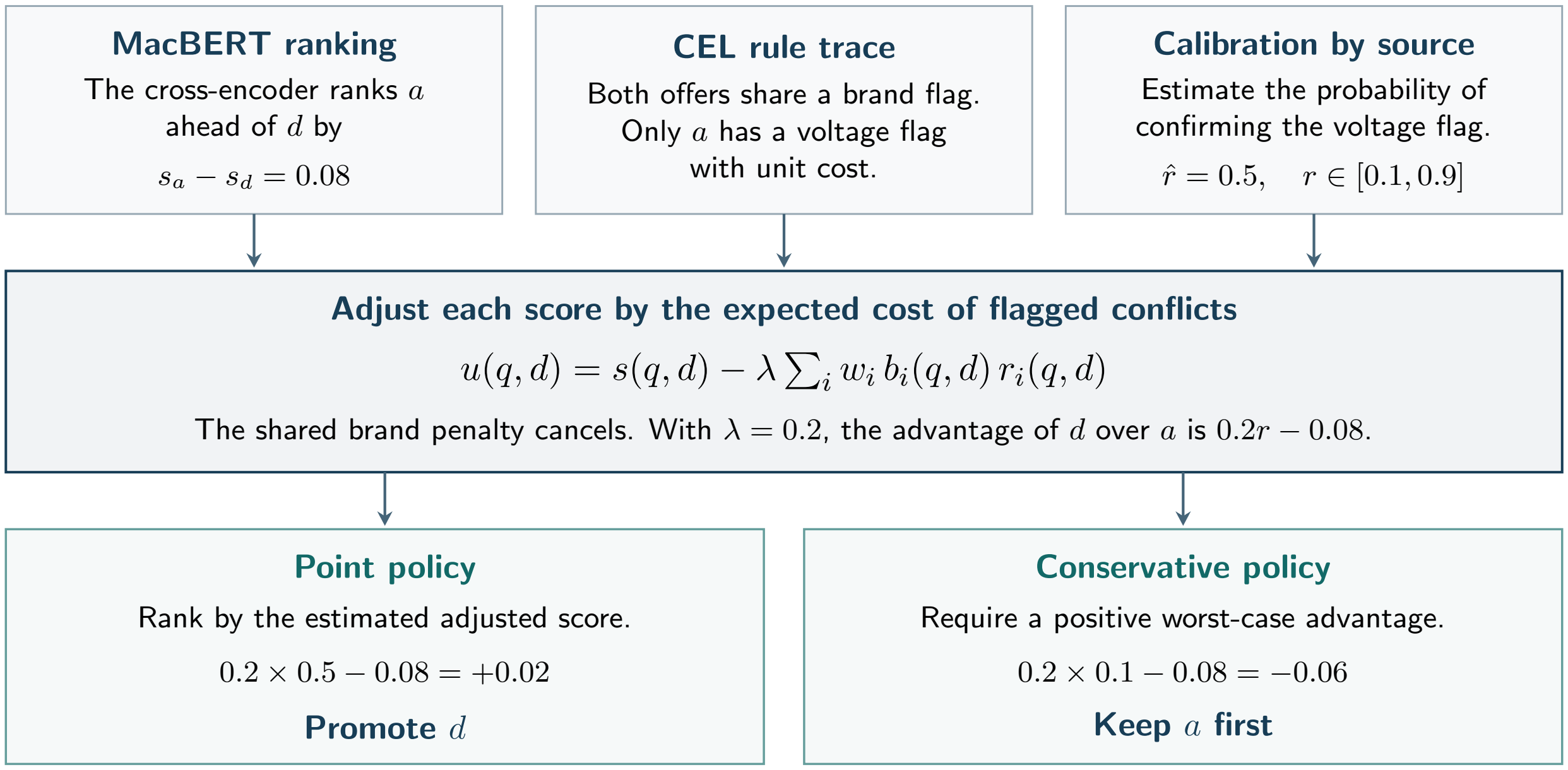

Figure~\ref{fig:framework} illustrates the decision for two offers. Both incur the same uncertain brand penalty. Only the semantic leader carries a voltage discrepancy. The estimated probability of confirming this discrepancy determines the expected benefit of a swap. A buyer who requires a decision that holds throughout an uncertainty interval can instead use the smallest benefit within that interval.

\subsection{Three-stage training of the semantic ranker}
\head{Stage 1. Contextual representation} We initialize the cross-encoder with pretrained Chinese MacBERT. Joint encoding lets the token representing a value attend to the attribute on the other side of the pair. A scalar head maps the representation of the first token to a logit $z_{qj}$ for item $j$. A forward pass scores one request--product pair. Products interact through the training objective, which compares logits within a request.

\head{Stage 2. Supervised listwise adaptation} We group a request with contrasting offers and optimize the distribution of scores within each group. For a group $q$ with positive total gain, let $g_{qj}=2^{y_{qj}}-1$ and let $\alpha_q$ be its weight. The supervised loss for a batch $B$ is
\begin{equation}\label{eq:listnet}
 \mathcal L_{\mathrm{sup}}=-\frac{1}{\sum_{q\in B}\alpha_q}
 \sum_{q\in B}\alpha_q\sum_{j\in C_q}
 \frac{g_{qj}}{\sum_{k\in C_q}g_{qk}}\log\frac{\exp z_{qj}}{\sum_{k\in C_q}\exp z_{qk}}.
\end{equation}
For a single positive and negative, the loss reduces to $\log(1+\exp(z_- - z_+))$. With graded supervision, the relative gains determine how much probability mass each acceptable item receives. The initial supervised pass uses 5,844,903 triplet groups. Its final checkpoint initializes both continuation runs.

\head{Stage 3. Reward-based refinement} The scorer induces a distribution over full permutations by sampling without replacement. GRPO compares the normalized discounted cumulative gain (nDCG) of each sampled permutation with the mean for that request. The gradient favors orderings whose utility exceeds the group average. A frozen copy of the initial checkpoint regularizes the update. We compare this route with continuing Eq.~\eqref{eq:listnet} on exactly the same lists. Figure~\ref{fig:training} shows the checkpoint lineage and Section~\ref{sec:training} gives the sampling objective.

This arrangement exposes one important difference between the losses. Consider two products graded 2 and 1. The supervised target assigns them probabilities $3/4$ and $1/4$. Even when every sampled permutation puts the first product ahead, the supervised gradient can adjust the logits toward those proportions. The sampled relative advantage is then zero. We measure how frequently the latter condition occurs in Section~\ref{sec:results}.

\subsection{From product knowledge to typed comparisons}
An attribute catalog associates each product type with fields that can distinguish variants. Brand and model identify the series of a breaker. Pole count and rated current help resolve members of the series. For a contactor, the arrangement of auxiliary contacts can serve a similar role. The catalog supplies field definitions, aliases, units and operators. The request determines which of these attributes constrain the purchase.

We represent a field by $(k,t,v,u,\ell)$, where $k$ names the attribute, $t$ specifies its type, $v$ is its normalized value, $u$ is the unit when applicable, and $\ell$ identifies the source record and span. A typed comparison $f_t$ acts on the request and offer fields. For measurements we first test dimensional compatibility and convert to a common unit. For identifiers we preserve suffixes unless the operator explicitly recognizes an alias. For example, interpreting a part code as a number would erase leading zeros. The schema in Table~\ref{tab:types} keeps these operations separate.

\begin{figure}[htbp]\centering
\begin{tikzpicture}[paper]
\fill[ink] (0,0) rectangle (460,35);
\foreach \x/\title/\sub in {10/Category schema/{Fields, units, aliases},141/Validate and compile/{Types and operators},294/Versioned snapshot/{Trigger index and CEL programs}}{\node[anchor=west,boxtitle,text=white] at (\x,11) {\title};\node[anchor=west,text=white] at (\x,24) {\sub};}
\foreach \x in {105,257}\draw[lineflow,draw=white] (\x,17)--++(24,0);
\draw[lineflow] (385,35)--(385,45)-|(180,58);\draw[lineflow] (325,45)--(325,58);\fill[ink] (325,45) circle(1.6pt);
\node[sectiontag,anchor=west] at (0,48) {BREAKER EXAMPLE};
\foreach \x/\t in {3/Field,60/Request,104/Offer,155/Check,219/Boolean,310/CEL,399/Decision}\node[boxtitle,anchor=west] at (\x,66) {\t};
\draw[ink!40] (0,76)--(460,76);
\fill[copper!10] (0,116) rectangle (267,136);
\foreach \y/\name/\req/\offer/\obs/\col/\port in {86/Brand/$b$/$b$/MATCH/ocean/94,106/Model/$m$/$m$/MATCH/ocean/102,126/Poles/2P/---/MISSING/copper/110,146/Current/63 A/63 A/MATCH/ocean/118}{
\node[anchor=west] at (3,\y) {\name};\node at (77,\y) {\req};\node at (114,\y) {\offer};
\node[anchor=west,text=\col,font=\ttfamily\footnotesize] at (155,\y) {\obs};
\draw[\col,thin] (197,\y)--(217,\y);\node[text=ink,font=\ttfamily\footnotesize] at (240,\y) {true};
\draw[ink,line width=.8pt] (260,\y)..controls (283,\y) and (281,\port)..(306,\port);}
\draw[fill=ocean!9,draw=ocean,line width=1pt] (306,85)--(326,85) ..controls (354,85) and (354,127)..(326,127)--(306,127)--cycle;
\node[boxtitle,text=ocean] at (324,106) {AND};\draw[lineflow] (347,106)--(380,106);
\node[boxtitle,text=ocean] at (419,106) {Strategy passes};
\node[text=slate] at (419,132) {Across strategies};
\node[text=slate] at (419,145) {ANY / ALL / BEST};
\draw[ink!22] (0,156)--(460,156);
\draw[lineflow,draw=copper,preaction={draw=white,line width=3pt,-}] (144,126)--(144,166);
\fill[copper] (144,126) circle(2.3pt);
\node[sectiontag,anchor=west,text=copper] at (1,176) {DECISION TRACE};
\node[anchor=west,text=copper,font=\ttfamily\footnotesize] at (107,176) {poles: MISSING};
\draw[lineflow,draw=copper] (192,176)--(231,176);
\node[anchor=west,boxtitle] at (242,176) {Ranking evidence};
\node[anchor=west] at (1,193) {Field, cause, source group and rule version};
\node[anchor=west] at (242,193) {Missing pole count remains observable.};
\end{tikzpicture}
\caption{Architecture of the Typed Rule Engine. The compiled breaker strategy accepts a missing optional pole count. All four inputs to CEL are true, but the trace preserves the distinction between an absent field and a confirmed match.}\label{fig:engine}
\end{figure}
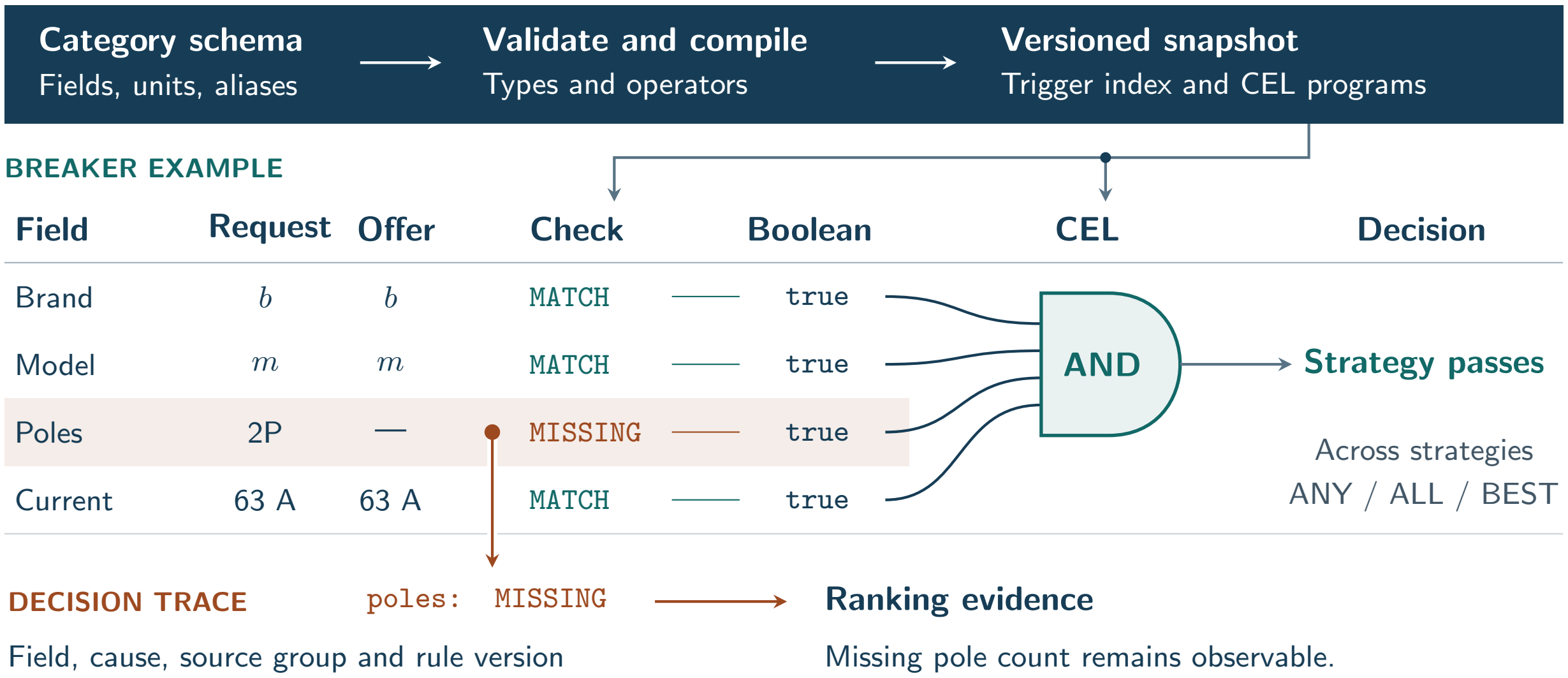

\head{Rule compilation and execution} The rule engine resolves attribute references and compiles a program for each strategy using Google's Common Expression Language (CEL)~\cite{googlecel}. At evaluation time, a trigger selects the applicable rule. Each handler supplies a typed comparison outcome, and a policy maps this outcome to a Boolean input. CEL computes the conjunction of the strategy's inputs. The engine then combines strategies and records the checks that determined the decision (Figure~\ref{fig:engine}).

The distinction between check outcomes and Boolean inputs is central to ranking. When an optional pole count is missing, the policy permits the strategy to continue. A confirmed two-pole match also permits it to continue. The same Boolean value thus represents two different observations. Retaining the trace allows the ranker to distinguish them. Appendix~\ref{sec:cel} follows a complete example through the compiled expression.

\head{Scope of the evidence}
We classify each explicit requirement $i\in I_q$ as supported, contradicted or unresolved. In Table~\ref{tab:examples}, the first two titles mention both voltages. The selected option establishes a contradiction in the first case and remains unknown in the second. The third offer supplies stronger evidence for the purchase despite the absence of a voltage in its title.

\begin{table}[ht]
\centering\small
\caption{Three offers for a requested 24 V DC unit. The source of the voltage changes the decision.}\label{tab:examples}
\begin{tabular}{@{}lll@{}}\toprule
Title & Selected variant & Voltage evidence \\ \midrule
12 V / 24 V DC family & 12 V DC & Contradicted \\
12 V / 24 V DC family & Unspecified & Unresolved \\
Controller, compact & 24 V DC & Supported \\ \bottomrule
\end{tabular}
\end{table}

\subsection{A decision rule for uncertain conflicts}
We now formalize the two decisions in Figure~\ref{fig:framework}.

Let $b_i(q,d)$ indicate an observed contradiction and let $r_i$ denote the conditional probability that a reviewer would confirm it, given the source and extraction diagnostics. Let $w_i\geq 0$ denote the cost of violating requirement $i$. We propose the score
\begin{equation}\label{eq:score}
 u(q,d)=s(q,d)-\lambda\sum_{i\in I_q} w_i b_i(q,d)r_i(q,d),\qquad \lambda\geq0 .
\end{equation}
We charge each underlying requirement once, even if multiple fields repeat it. Under additive costs the sum is the expected penalty from flagged contradictions by linearity of expectation. The construction allows dependent errors across fields. It assigns no positive credit to missing evidence and leaves unflagged violations to the base model. To implement this rule, group contradictions by attribute and evidence source. Among $n_h$ flags in group $h$, let $c_h$ be the number confirmed by adjudication. A smoothed estimate is $\widehat r_h=(c_h+\kappa r_0)/(n_h+\kappa)$, where $r_0$ is the pooled confirmation rate and $\kappa>0$ controls pooling. Estimate rates on labeled calibration requests, then select $\kappa$ and $\lambda$ on separate development requests. The calibration design samples flags independently of whether they change the winner. This prevents the score gap from determining which contradictions receive labels.

Write $P_d$ for the sum in Eq.~\eqref{eq:score}. If $s_a>s_b$, the lower-scored candidate $b$ moves ahead precisely when $\lambda(P_a-P_b)>s_a-s_b$. For example, let a single discrepancy have unit cost, let $\lambda=0.2$, and let the initial gap be 0.08. If only $a$ is flagged, its estimated reliability must exceed 0.4 for a swap. The same flag can change the order of two nearly tied offers while preserving a large gap.

\head{Sensitivity to estimation error} Suppose each estimated reliability differs from its target by at most $\epsilon_i$ for either candidate. The error in their adjusted gap is bounded by
\begin{equation}
 \lambda\sum_i w_i(b_i(q,a)+b_i(q,b))\epsilon_i .
\end{equation}
This follows by applying the triangle inequality to the two penalties. A positive adjusted margin above this bound preserves its sign under every allowed perturbation. For smaller margins, one conservative alternative retains the original order of the leading product unless a challenger exceeds the bound. Estimating useful error bounds requires labeled conflicts, particularly for rare attributes.

\subsection{A certificate for shared sources of uncertainty}\label{sec:margin}
A brand alias table can affect hundreds of products at once. Treating the corresponding errors as separate perturbations overstates the uncertainty of a comparison. To account for shared parameters, aggregate the weights of the flags for product $d$ into a vector $x_d$, where $x_{dh}$ is the total flagged weight assigned to reliability group $h$. The grouped penalty is $x_d^\top r$. Let $a$ be the semantic leader, $d$ a challenger, $v=x_a-x_d$ and $g=s_a-s_d\geq 0$. We allow $r_h$ to range over $[L_h,U_h]\subseteq[0,1]$. The smallest adjusted advantage of $d$ over $a$ is
\begin{equation}\label{eq:robust}
 m_{da}=\lambda\left(\sum_{h:v_h>0}v_hL_h+\sum_{h:v_h<0}v_hU_h\right)-g .
\end{equation}
\textbf{Proposition 1.} For a rectangular set of admissible reliabilities, challenger $d$ strictly beats $a$ for every admissible parameter vector if and only if $m_{da}>0$.

\textit{Proof.} The adjusted difference is $u_d-u_a=\lambda v^\top r-g$. Every positive coefficient attains its minimum at the lower endpoint of its interval, and every negative coefficient attains its minimum at the upper endpoint. The rectangle contains the resulting vector. Substitution gives Eq.~\eqref{eq:robust}. If the minimum is zero, a tie is possible and the original leader takes precedence. \hfill\rule{5pt}{5pt}

For simultaneous coverage, the calibration procedure can allocate an error budget across groups and cluster observations by procurement template to account for repeated requests.

\head{Worked decision} Suppose both candidates incur a unit brand flag from the same alias table with reliability in $[.2,.9]$. Only the leader also incurs a unit voltage flag from a selected option with reliability in $[.7,.9]$. At $g=.08$ and $\lambda=.2$, the worst-case advantage is $.2\times.7-.08=.06$. The uncertain brand term cancels. If the voltage instead comes from an ambiguous source with interval $[.1,.9]$, the lower margin becomes $-.06$. A point estimate of $.5$ would still trigger a swap. This example distinguishes a decision that depends on calibration from one stable throughout the interval.

\subsection{From pair decisions to a ranked list}
Algorithms~\ref{alg:point} and~\ref{alg:robust} in Appendix~\ref{sec:algo} give both policies for a fixed pool. The point policy sorts all offers by $u$, breaking exact ties by the original rank. The conservative policy computes Eq.~\eqref{eq:robust} against the original leader for each challenger. It promotes the highest point-scoring challenger among those with positive lower margin, then keeps the relative order of the remaining offers. If the set is empty it leaves the list unchanged. Comparing every challenger to a single anchor avoids imposing an arbitrary order on pairs for which the evidence is inconclusive. The certificate concerns improvement over the original leader. Another challenger can still have higher utility for some parameter values.

For $m$ offers and $H$ reliability groups, dense vectors require $O(mH)$ arithmetic to evaluate all leader comparisons. Selecting one challenger uses a linear scan. Full point sorting adds $O(m\log m)$ comparisons. A sparse implementation first computes $\sum_h x_{ah}L_h$ for the leader, then updates only the coordinates present in each challenger, replacing $x_{ah}L_h$ by the signed endpoint contribution in Eq.~\eqref{eq:robust}. The resulting scan takes time linear in the number of offers and nonzero entries once flags are available. Attribute extraction and normalization have separate costs.

\head{Scale dependence} If a deployment replaces $s$ by $cs+b$ with $c>0$, setting $\lambda'=c\lambda$ preserves every point and conservative decision. Substituting the new parameters multiplies each margin by $c$. Clipping or a nonlinear transform need not preserve this property. In particular, clipping can turn distinct logits into ties. We therefore express perturbations in the native units of a single score export and separately count ties.

\section{Offline Experiments and Historical Replays}
\subsection{Training controls}\label{sec:training}
We compare two ways of refining the same MacBERT checkpoint. Supervised continuation minimizes Eq.~\eqref{eq:listnet} on the new graded lists. GRPO uses their grades to reward complete orderings. Both runs traverse the same lists once and make two updates per batch. Table~\ref{tab:budget} reports the common training budget and the additional sampling cost of GRPO.

\begin{table}[htbp]\compacttable
\caption{MacBERT training settings. Both right-hand columns start from the checkpoint in the first column. Elapsed time includes saving and auxiliary evaluation.}\label{tab:budget}
\begin{tabular}{@{}lrrr@{}}\toprule
Setting & Initial listwise & Supervised control & GRPO \\ \midrule
Training groups & 5,844,903 & 13,351 & 13,351 \\
Groups per batch & 32 & 8 & 8 \\
Learning rate & $2\times10^{-5}$ & $5\times10^{-6}$ & $5\times10^{-6}$ \\
Optimizer updates & 182,654 & 3,338 & 3,338 \\
Sampled permutations & 0 & 0 & 106,808 \\
Checkpoint & Final & Final & Final \\
Elapsed time (s) & --- & 406.92 & 428.30 \\ \bottomrule
\end{tabular}
\end{table}

For grades $y_j\in\{0,1,2\}$ the gain is $g_j=2^{y_j}-1$. GRPO draws eight independent orderings from a Plackett--Luce distribution per group. For a permutation $\pi$ of $m$ candidates with logits $z_j$ and a sampled reward $R_j$, the policy and standardized advantage are
\begin{equation}
 p_\theta(\pi)=\prod_{k=1}^{m}\frac{\exp z_{\pi_k}}{\sum_{l=k}^{m}\exp z_{\pi_l}},\qquad
 A_j=\frac{R_j-\bar R}{\sigma_R+10^{-6}} .
\end{equation}
Here $R_j$ is full-list normalized discounted cumulative gain (nDCG) on rule-derived grades. The implementation sets all advantages to zero if the observed reward range is at most $10^{-7}$. It clips the importance ratio at $1\pm0.2$ and adds the exact KL divergence to the frozen starting policy with weight 0.02. Exact enumeration is restricted to lists of at most seven candidates.

\subsection{Three evaluation units}
\head{Pairs} A fixed set contains 2,429 positive and 1,574 negative pairs. We use ROC-AUC and average precision (AP) to compare scores across thresholds. The archived analysis selected an accuracy-maximizing threshold for each model on these same pairs. We use these operating points to explain changes in error counts. Historical overlap with the initial triplets remains unknown.

\head{Requests}\label{sec:replay} A separate replay ran two pipelines over 2,000 requests with the same index snapshot and legacy rules. One upstream mismatch left 1,999 comparisons. The partition routine shuffled sorted request identifiers with a fixed seed before allocating 400 to calibration and 1,600 to evaluation. The upstream mismatch removed one evaluation request. The earlier BERT system used 128 tokens and a sigmoid transformation. The MacBERT system used 256 tokens and clipped $(s+16)/33$ to $[0,1]$. This comparison measures the combined pipeline change.

We evaluate end-to-end relevance using GBS, with pairwise judgments supplied by JEV~\cite{li2026jevjudge} and checked by human review of a sample. Identical ordered evidence yields a tie. Otherwise, JEV compares the lists in both presentation orders. We map both decisions back to system identity. Disagreement or an uncertain vote yields an unresolved case. Let $Z$ equal $+1$ for a new-system win, $-1$ for a loss and zero for ties or unresolved cases. For $N$ evaluation requests, the reported GBS is the net preference in percentage points,
\begin{equation}\label{eq:gbs}
 \mathrm{GBS}=\frac{100}{N}\sum_{q=1}^{N}Z_q
 =100\,\frac{N_{\mathrm{win}}-N_{\mathrm{loss}}}{N}.
\end{equation}
Ties and unresolved cases remain in the denominator. Human spot checks verify the automated judgments against the original procurement requests and returned product evidence. We calculate normal intervals using the sample standard deviation of $Z$ across requests. These intervals describe sampling variability under independent requests. We separately assess the effect of unresolved judgments.

\head{Rule decisions} We compare exact-match decisions under legacy and migrated rules on extracted brand and model attributes. To measure how sensitive these checks are to their inputs, we run two extraction configurations on the same 100 weakly positive pairs. We count changes in exact-match flags. A separate replay after an operator correction compares a migrated rule profile with a profile containing brand-specific changes. The outcome in both replays is a change in the exact-match decision.

\subsection{Linking requests to the candidates a reranker can use}
For system $j\in\{0,1\}$ write $R_j^K(q)$ for the set of products returned through position $K$ and $t_j(q)$ for its first offer when one exists. The export contains 118,191 retained rows for the older arm and 119,491 for the newer arm after restricting identifiers to the 1,599 evaluation requests. We join on the request identifier and product identifier, using the product code when the identifier is absent. Each key occurs once per arm. A retained row can have no returned rank. Only ranked rows contribute to $R_j^K$.

We ask which first-place wins by system 1 a permutation of $R_0^K$ could reproduce by product identity. For a win set $W$, define
\begin{equation}\label{eq:attain}
 B_K=\frac{1}{|W|}\sum_{q\in W}\mathbf{1}\{t_1(q)\in R_0^K(q)\} .
\end{equation}
Every permutation selects its winner from the original set, so $B_K$ is an upper bound on the fraction of those wins for which it can return that exact product. An oracle that knows the desired product attains this bound by moving it to the front whenever present. A different product might satisfy the same buyer equally well. Thus the bound concerns replication of a specific choice. We also count mutual inclusion, which requires both leaders to appear in both shortlists.

\subsection{Separating sensitivity from conflict prevalence}
To study the geometry of the semantic scores, we create a second population using every retained row with an actual MacBERT score, including rows with no final returned rank. We order these rows by the stored normalized semantic score, breaking ties by their retained order. This defines a semantic leader that can differ from the final pipeline winner. Of 1,599 requests, 1,551 contain a scored product and 1,530 contain at least two. For a hypothetical penalty $p$ on the leader alone, let
\begin{equation}\label{eq:exposure}
 N_q(p)=\sum_{d\ne a}\mathbf{1}\{s_a-s_d<p\},\qquad
 E_j(p)=\frac{1}{1530}\sum_q\mathbf{1}\{N_q(p)\geq j\}.
\end{equation}
Here $E_1$ measures how often the winner changes and $E_j$ measures how often at least $j$ challengers pass it. We round differences to twelve decimal places before strict comparison. A zero penalty leaves a tie intact. A positive penalty on one tied leader immediately breaks it. We also repeat the calculation within the ten returned positions, reordering them by semantic score for this diagnostic.

\section{Results}\label{sec:results}
\subsection{Reward variation during MacBERT refinement}
\begin{table}[ht]
\centering\small
\caption{Single-seed continuation on 4,003 pairs. False positives and negatives use each model's accuracy-maximizing threshold on these pairs.}\label{tab:train}
\begin{tabular}{@{}lrrrrr@{}}\toprule
Model & ROC-AUC & AP & FP & FN & F1 \\ \midrule
Initial listwise model & .813916 & .873736 & 612 & 433 & .7925 \\
Supervised continuation & .776171 & .854115 & 582 & 615 & .7519 \\
GRPO continuation & .817519 & .872122 & 508 & 531 & .7851 \\ \bottomrule
\end{tabular}
\end{table}
The GRPO run exceeded the supervised continuation by 0.04135 AUC, but improved over the starting point by only 0.00360 (Table~\ref{tab:train}). Its AP fell by 0.00161. At the selected operating points, GRPO removed 104 false positives and added 98 false negatives. The net gain was six correct predictions. A larger precision gain thus coincided with lower recall.

The run recorded a mean sampled reward of 0.99967. Only 129 of 13,351 groups yielded variation across eight rewards. For the remaining groups the relative-advantage term contributed no update, although the KL term could still contribute. Increasing the number of equally easy lists would give a poor measure of training signal. A more informative test would hold updates fixed and vary the share of lists containing same-family variants with competing grades.

\subsection{Pairwise discrimination across checkpoints}
The 4,003 pairs contain 3,998 distinct query strings after trimming whitespace. We drew 5,000 bootstrap samples of query identifiers with replacement, giving each pair the multiplicity of its query and applying the same weights to every checkpoint. We recomputed the metrics within each draw, grouping identical scores before integrating the precision--recall curve. Table~\ref{tab:boot} gives the 2.5th and 97.5th percentiles of paired differences.
\begin{table}[htbp]\centering\small
\caption{GRPO minus each comparator. Intervals describe query resampling with the three fitted models held fixed.}\label{tab:boot}
\begin{tabular}{@{}llrr@{}}\toprule
Comparator & Metric & Difference & 95\% interval \\ \midrule
Initial & ROC-AUC & $+.00360$ & $[+.00155,+.00575]$ \\
Initial & AP & $-.00161$ & $[-.00462,+.00137]$ \\
Supervised continuation & ROC-AUC & $+.04135$ & $[+.03173,+.05061]$ \\
Supervised continuation & AP & $+.01801$ & $[+.01081,+.02502]$ \\ \bottomrule
\end{tabular}\end{table}
The larger AUC gain over continued supervision partly reflects a decline in the supervised branch. Relative to the initial checkpoint, the interval for AUC lies above zero and the interval for AP spans zero. Nearly every query occurs only once in this collection, so we examine within-request ordering on separate candidate lists.

\begin{table}[htbp]\centering\small
\caption{Sensitivity to archived review flags. Each cell reports ROC-AUC / AP on the same rows for all three models.}\label{tab:flags}
\begin{tabular}{@{}lrccc@{}}\toprule
Review subset & Pairs & Initial & Supervised & GRPO \\ \midrule
All &4,003&.8139 / .8737&.7762 / .8541&.8175 / .8721\\
Exclude drop and review &3,688&.8110 / .8651&.7715 / .8438&.8154 / .8641\\
Explicitly retained &3,550&.8169 / .8678&.7777 / .8472&.8205 / .8665\\ \bottomrule
\end{tabular}\end{table}

The AUC ordering persists under both restrictions in Table~\ref{tab:flags}. The starting checkpoint also retains the highest AP in all three subsets. 

\head{Where the relative signal occurs} We counted the first rollout update in each batch to avoid counting reused samples twice. The 129 groups with nonconstant rewards occur in 116 of 1,669 batches. The other 1,553 batches have zero sampled relative advantage throughout. A batch can still move the parameters through the KL term or optimizer state. A constant sampled reward can arise when all grades are equal or when the sampler repeatedly selects orderings with equal utility. The logs establish the frequency of the event, while distinguishing these mechanisms requires the list grades and permutation probabilities together.

\subsection{Availability accounts for part of the observed preference}
\begin{table}[ht]
\centering\small
\caption{JEV-based GBS evaluation with human spot checks. Each row covers the same 1,599 requests. GBS and its 95\% interval are in percentage points.}\label{tab:judge}
\begin{tabular}{@{}lrrrrrr@{}}\toprule
Depth & Wins & Ties & Losses & Unresolved & GBS & 95\% interval \\ \midrule
1 &344&889&189&177&9.69&[6.90, 12.48]\\
3 &453&617&252&277&12.57&[9.37, 15.77]\\
10&407&501&234&457&10.82&[7.76, 13.88]\\ \bottomrule
\end{tabular}
\end{table}
At rank one, both systems returned products for 1,513 requests. On this subset the new system won 305 and lost 188. The other 86 requests comprised 41 shared empty results, 44 results returned only by the new system and one only by the old system. These contributed $39-1=38$ of the 155 net wins, or 24.5\%. A ranking-only intervention on a fixed nonempty pool cannot account for this component.

The largest point estimate occurs at depth three. The paired difference from depth one is 2.88 points, with a 95\% interval of $[-0.10,5.86]$. The interval includes zero. At depth one, 164 of 177 unresolved cases arose from disagreement across presentation orders. Assigning every unresolved case to either side gives a sensitivity range from $-1.38$ to $20.76$ points. This range addresses a different source of uncertainty from the sampling intervals in Table~\ref{tab:judge}. The calibration split produced a first-place net preference of $-0.75$ points, making the choice of split material.

\subsection{How many preferred offers can the old shortlist recover?}
Of the 1,513 requests with products on both sides, 688 had the same first product. All 688 were ties. Of the remaining 825, just 129 had both leaders in both top-three lists. Expanding the cutoff to ten increased mutual inclusion to 335. Table~\ref{tab:cross} relates membership to the original first-place judgment.

\begin{table}[htbp]\centering\small
\caption{First-place preferences for the 825 requests with distinct leaders and two nonempty lists. Presence is evaluated in the other system's top ten. A win favors the new pipeline.}\label{tab:cross}
\begin{tabular}{@{}llrrrrr@{}}\toprule
New in old & Old in new & Requests & Wins & Ties & Losses & Unresolved \\ \midrule
Yes & Yes &335&101&90&76&68\\
Yes & No  &147&76&14&25&32\\
No  & Yes &110&43&23&24&20\\
No  & No  &233&85&29&63&56\\ \midrule
Total &&825&305&156&188&176\\ \bottomrule
\end{tabular}\end{table}

When the old shortlist contains the new leader, the new system wins 177 times and loses 101 times. The 177 wins cover 51.5\% of all 344 wins. Of the other 167, the old system returned nothing in 39 cases and returned a different shortlist in 128. A method restricted to the old top ten has no opportunity to choose the preferred product in either group. In the reverse direction, the new top ten contain the old winner in 100 of the 189 old-system wins. 

\begin{figure}[htbp]
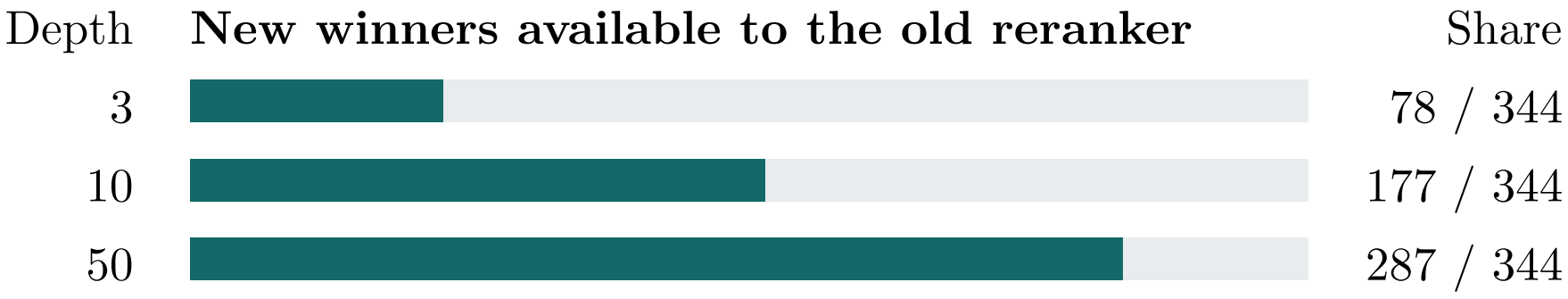
\centering\small
\begin{tabular}{@{}rlr@{}}
\multicolumn{1}{c}{Depth}&\multicolumn{1}{l}{\textbf{New winners available to the old reranker}}&Share\\[4pt]
3 &\textcolor{ocean}{\rule{53.51pt}{9pt}}\textcolor{ink!10}{\rule{182.49pt}{9pt}}&78 / 344\\[4pt]
10&\textcolor{ocean}{\rule{121.43pt}{9pt}}\textcolor{ink!10}{\rule{114.57pt}{9pt}}&177 / 344\\[4pt]
50&\textcolor{ocean}{\rule{196.90pt}{9pt}}\textcolor{ink!10}{\rule{39.10pt}{9pt}}&287 / 344\\[4pt]
\end{tabular}
\caption{Exact winner recovery bound from Eq.~\eqref{eq:attain}. The shaded remainder includes 39 wins against an empty result at every depth.}\label{fig:reach}
\end{figure}

Expanding the list from ten to fifty makes 110 additional preferred offers available (Figure~\ref{fig:reach}). This calculation holds the original first-place judgments fixed throughout. Depth indexes the choices available to a reranker. In Table~\ref{tab:judge}, by contrast, depth changes the list shown to the judge. Even mutual inclusion does not make the two complete lists identical. Only 278 of the 1,513 jointly nonempty requests have the same set of products through rank ten.

\subsection{A small penalty can expose several alternatives}
\begin{table}[htbp]\centering\small
\caption{Leader-only stress test. The three middle columns count lists with at least $j$ challengers passing the semantic leader. The last column repeats the first count on the top ten ordered by stored semantic scores. Each population has 1,530 eligible lists.}\label{tab:stress}
\begin{tabular}{@{}rrrrr@{}}\toprule
Penalty $p$ & $j=1$ & $j=3$ & $j=10$ & Top ten, $j=1$\\ \midrule
.005&650&201&62&652\\
.010&814&321&89&802\\
.025&1,077&618&203&1,071\\
.050&1,281&952&465&1,273\\
.100&1,428&1,241&878&1,416\\ \bottomrule
\end{tabular}\end{table}
At $p=.01$, a second product passes the leader on 53.2\% of the retained lists (Table~\ref{tab:stress}). In 350 of these lists the two highest scores are identical. Excluding all top ties leaves 464 changes among 1,180 lists, or 39.3\%. In 321 lists at least three challengers pass the original leader. A binary comparison between the first two products would miss the number of potentially consequential decisions downstream.

This intervention deliberately assigns the same penalty to every leader. Under Eq.~\eqref{eq:score} a unit flag with $\lambda=.05$ and $r=.2$ gives exactly this perturbation if all challengers have zero penalty. If the leader's penalty is at most $.01$ and other penalties are nonnegative, 814 is an upper bound on the number of leader changes under the same tie convention. The true frequency depends on how often leaders are flagged and whether their challengers share those flags. The top-ten column illustrates another detail. Truncation can remove the semantic leader itself, so the count of near ties need not decline as the pool shrinks.

\head{Conditioning on a unique leader} Removing the 350 initial ties changes the interpretation of the perturbation curve. At penalties of .005, .010 and .025, respectively, 300, 464 and 727 of the remaining 1,180 leaders lose first place. At .010, at least three challengers overtake the leader on 167 lists and at least ten do so on 46. This multiplicity motivates comparing each challenger with the original leader rather than testing only the runner-up.

\subsection{Sensitivity of rule decisions to attribute extraction}
In the first extraction configuration, 17 of 100 pairs changed from positive to negative under rule migration. Eleven involved inconsistent brand aliases alone, four involved abbreviated or truncated model codes alone, and two involved both. In the second configuration 26 changed, including 22 model-only cases. The change in the dominant error category is more pronounced than the difference in total counts.

\begin{figure}[ht]
\centering
\setlength{\fboxsep}{7pt}
\begin{tabular}{rcc}
&\multicolumn{2}{c}{\textbf{Brand-specific profile}}\\
Migrated profile & Negative & Positive \\
Negative & \colorbox{ink!10}{\makebox[78pt]{66 retained}} & \colorbox{ocean!20}{\makebox[78pt]{12 added}}\\[4pt]
Positive & \colorbox{orange!22}{\makebox[78pt]{3 removed}} & \colorbox{ink!10}{\makebox[78pt]{19 retained}}\\
\end{tabular}
\caption{Paired decisions for 100 weakly labeled products after the operator correction. The total number of positive decisions grew from 22 to 31. Fifteen decisions changed.}\label{fig:flow}
\end{figure}
Figure~\ref{fig:flow} shows why a reviewer should inspect both directions. An increase in positive decisions could recover eligible items or admit additional conflicts. Reviewing only the twelve additions would miss the three removals.

Linking the same 100 pairs across the two extraction configurations shows that eight migration reversals occur under both. Nine occur only in the first configuration and eighteen only in the second. The overlap is $8/(17+26-8)=22.9\%$. The difference in totals is nine, yet 27 pairs change reversal status. The post-correction comparison in Figure~\ref{fig:flow} fixes the extractor and varies the rule profile instead.

\head{Agreement on a decision can hide a change of cause} Among the eight pairs that reverse under both configurations, six change from a brand-only mismatch to a model-only mismatch. The other two move from both attributes to a single attribute. Thus every shared reversal has a different recorded set of causes (Figure~\ref{fig:attribution}). A calibration scheme that retains only the final flag would assign the same input to each of these paired observations. The attribute trace identifies which reliability estimate enters the penalty.

\section{Discussion}
\head{Where a ranking intervention can act} The E9 example has different consequences depending on when the pole count disappears. Losing the token during query processing can change which products reach the ranker. Losing it during comparison changes the evidence for offers already present. The first mechanism requires examining candidate membership. The second can be isolated by holding candidates fixed and changing the evidence used to rank them.

The replay makes this distinction measurable. Among 1,530 requests with at least two scored candidates, the semantic leader is the final first offer on 734 requests. On 476 others it appears elsewhere in the returned top ten, and on 320 it falls outside that list or receives no returned rank. Restricting the analysis to unique semantic leaders yields the corresponding counts 550, 372 and 258. A study restricted to displayed items would consequently exclude a substantial set of decisions already made by other stages of the pipeline.

\head{What a conflict should cost} A fixed penalty treats a truncated model code and an incompatible current rating alike whenever their weights are equal. The replay shows that a change of extractor can switch the apparent cause of a mismatch. In the proposed policy a change in source alters the estimated confirmation probability. The severity of supplying a wrong part remains a property of the purchase requirement. This separation lets practitioners reassess a changed extractor without redefining the costs of all affected requirements.

\head{Recoveries and losses} A rule can reduce visible violations by promoting offers whose specifications are missing. The principal outcome for the fixed-candidate study therefore counts both directions of change in verified eligibility. Independent assessment of the actual variant distinguishes a recovered eligible offer from a substitution whose status remains unknown. Appendix~\ref{sec:protocol} specifies the annotation and ablation design for a stable production window.

\section{Conclusion}
Industrial product ranking requires a judgment about both the meaning of a specification and the reliability of the record that supplies it. Training on industrial lists yielded little variation in sampled rewards, while the rule replays uncovered differences that a binary match label conceals. In all eight shared reversals, the two extractors led the rule engine to flag different sets of attributes. Our ranking rule relates the strength of this evidence to the semantic score gap. When two offers share a source of uncertainty, only the difference in their exposure to that source affects the decision to change the winner.

\bibliographystyle{unsrt}
\bibliography{references}
\clearpage
\appendix
\setcounter{figure}{0}\setcounter{table}{0}
\renewcommand{\thefigure}{A.\arabic{figure}}\renewcommand{\theHfigure}{app.\arabic{figure}}
\renewcommand{\thetable}{A.\arabic{table}}\renewcommand{\theHtable}{app.\arabic{table}}
\section{APPENDIX}\label{sec:appendix}
\subsection{Characteristics of Industrial Product Search}\label{sec:examples}
A material line names a unit of purchase. A line for a welding torch may specify its series, the type of welding and a preferred supplier. A nozzle sold for that series can share every model token with the torch. For a buyer browsing accessories this is useful evidence of compatibility. For a procurement team filling the original line, the supplier must offer the torch itself. We therefore identify the object of purchase before comparing its attributes.

\begin{table}[htbp]\compacttable
\caption{Industrial Product Matching Examples. Selected inputs from the 15-case boundary suite, translated and shortened. The last column describes the decisive field in the records.}\label{tab:typed}
\begin{tabular}{@{}>{\raggedright\arraybackslash}p{125pt}>{\raggedright\arraybackslash}p{121pt}>{\raggedright\arraybackslash}p{192pt}@{}}\toprule
Requested item & Offered item & Evidence for review \\ \midrule
E9 2P 63A breaker & E9 3P 63A breaker & Series and current agree. The pole count conflicts. \\
E9 2P 63A breaker & E9 2P 32A breaker & The lower rated current violates the stated requirement. \\
E9 2P 63A breaker & E9 2P breaker & The offer omits the current rating. \\
E9 63A breaker & E9 2P 63A breaker & The buyer specifies no pole count. \\
ABB SH201 breaker & ABB SH202 breaker & The model suffix differs. \\
15AK welding torch & 15AK torch nozzle & The code identifies a compatible accessory. \\
MFZ-ABC4, 4KG & MFZ-ABC4, 4kg & Unit normalization recovers an identical charge mass. \\ \bottomrule
\end{tabular}
\end{table}

\head{Asymmetric missingness} The third and fourth rows of Table~\ref{tab:typed} illustrate why the direction of comparison matters. If the request omits a pole count, that field imposes no explicit purchase requirement. If the offer omits a requested current rating, there is a requirement whose satisfaction remains unresolved. A symmetric measure of attribute overlap assigns a similar score to these two cases. The ranking trace distinguishes them by recording which side supplied each field.

\head{Repeated templates} Two enterprises can use the same abbreviation for different internal standards. Conversely, thousands of lines can share a description template while differing in one code. The template can make otherwise independent procurement lines easy to recognize. We use the line as the unit of ranking and the repeated template as a grouping variable for the prospective evaluation in Appendix~\ref{sec:protocol}.

\subsection{Industrial Product Matching Pipeline}\label{sec:pipeline}
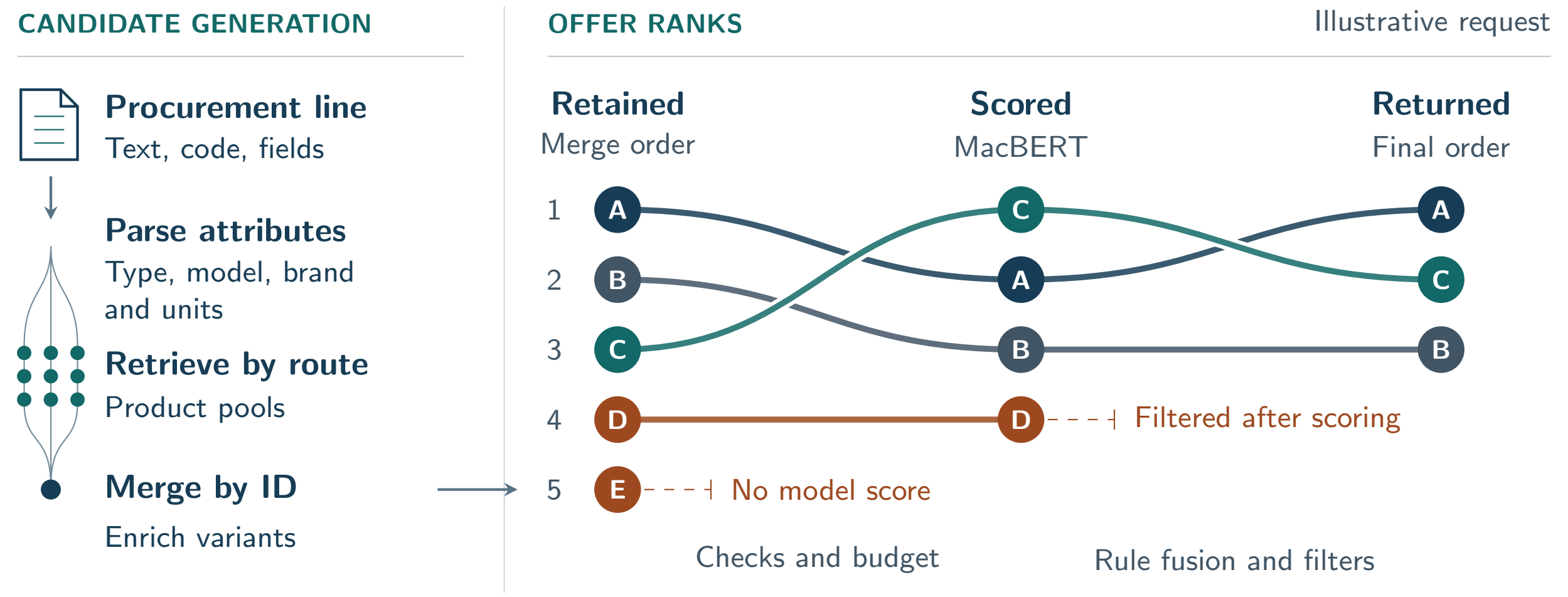
\begin{figure}[htbp]\centering
\begin{tikzpicture}[paper]
\node[sectiontag,anchor=west] at (0,5) {CANDIDATE GENERATION};
\node[sectiontag,anchor=west] at (159,5) {OFFER RANKS};
\node[anchor=east,text=slate] at (460,5) {Illustrative request};
\draw[ink!28] (0,15)--(134,15) (159,15)--(460,15);
\draw[ink!20] (146,0)--(146,176);
\draw[ink,line width=.8pt] (1,25)--(13,25)--(18,30)--(18,46)--(1,46)--cycle (13,25)--(13,30)--(18,30);
\foreach \y in {33,37,41}\draw[ocean] (5,\y)--(14,\y);
\node[boxtitle,anchor=west] at (26,30) {Procurement line};
\node[anchor=west] at (26,43) {Text, code, fields};
\draw[lineflow] (10,51)--(10,64);
\node[boxtitle,anchor=west] at (26,67) {Parse attributes};
\node[anchor=west,align=left] at (26,85) {Type, model, brand\\and units};
\foreach \x in {2,10,18}{\draw[ink!60] (10,72) .. controls (10,86) and (\x,85) .. (\x,102) --(\x,119) .. controls (\x,132) and (10,128) .. (10,144);\foreach \y in {104,111,118}\fill[ocean] (\x,\y) circle(2.15pt);}
\node[boxtitle,anchor=west] at (26,108) {Retrieve by route};
\node[anchor=west] at (26,121) {Product pools};
\fill[ink] (10,145) circle(3pt);
\node[boxtitle,anchor=west] at (26,145) {Merge by ID};
\node[anchor=west] at (26,159) {Enrich variants};
\draw[lineflow] (126,145)--(150,145);
\foreach \x/\h/\s in {180/Retained/Merge order,301/Scored/MacBERT,427/Returned/Final order}{\node[boxtitle] at (\x,29) {\h};\node[text=slate] at (\x,42) {\s};}
\foreach \y/\r in {61/1,82/2,103/3,124/4,145/5}\node[text=slate] at (161,\y) {\r};
\foreach \a/\b/\c/\id/\col in {61/82/61/A/ink,82/103/103/B/slate,103/61/82/C/ocean,124/124/0/D/copper,145/0/0/E/copper}{
\ifnum\b>0 \draw[draw=\col!85,line width=1.8pt,preaction={draw=white,line width=4pt}] (180,\a).. controls (238,\a) and (243,\b)..(301,\b);\fi
\ifnum\c>0 \draw[draw=\col!85,line width=1.8pt,preaction={draw=white,line width=4pt}] (301,\b)..controls (361,\b) and (367,\c)..(427,\c);\fi
\foreach \x/\y in {180/\a,301/\b,427/\c}{\ifnum\y>0 \fill[\col] (\x,\y) circle(7pt);\node[sectiontag,text=white] at (\x,\y) {\id};\fi}}
\foreach \x/\y/\t in {180/145/No model score,301/124/Filtered after scoring}{\draw[copper,dashed] (\x+8,\y)--++(20,0);\draw[copper] (\x+28,\y-3)--++(0,6);\node[anchor=west,text=copper] at (\x+34,\y) {\t};}
\node[text=slate] at (240,166) {Checks and budget};
\node[text=slate] at (365,166) {Rule fusion and filters};
\end{tikzpicture}
\caption{Industrial Product Matching Pipeline. Each letter tracks one offer. C leads on semantic score, but A ranks first after fusion and filtering. D contributes to the score analysis despite being filtered. E has no observed score.}\label{fig:pipeline}
\end{figure}

Figure~\ref{fig:pipeline} follows a single material line from parsing to the displayed list. The scene configuration determines the accessible product pools. The query processor supplies structured attributes to retrieval and matching. When it truncates a model identifier, both stages can inherit the same error.

\head{Candidate identity and fusion} Each route returns an ordered list. The merger identifies repeated offers by product ID. In the weighted reciprocal rank configuration, the contribution of route $j$ for an item at position $k$ is $w_j/(60+k)$. Contributions are summed over routes that returned the item. This convention rewards agreement between routes without comparing their raw scores. A later enrichment step supplies variant fields such as model, units and packaging. Two suppliers can sell equivalent parts through different product IDs. The reachability analysis preserves these distinct identities because its endpoint is recovery of a particular offer.

\head{Three observable positions} For each retained row we distinguish its position after merging, its rank among model-scored offers and its final returned position. A missing returned position can arise after a score has been produced. In the reverse direction, a matching policy can retain an offer without a model score. We reconstruct the semantic ranking only where a score is observed. Ties use the retained order. All calculations of displayed membership use the final returned position.

\head{Coverage accounting} Of the 1,599 evaluation requests, 48 have no scored offer in the MacBERT export and 21 have exactly one. The other 1,530 permit a comparison between at least two scores. A separate analysis counts 1,513 requests with a displayed result from both systems. These two populations answer different questions about the same replay. The former measures the effect of changing a semantic score. The latter allows a judge to compare two returned products.

\subsection{Dataset Construction and Model Training Details}\label{sec:traindetail}
\begin{figure}[htbp]\centering
\begin{tikzpicture}[paper]
\foreach \x/\n/\title in {0/1/Initialization,108/2/Listwise adaptation,271/3/GRPO refinement}{\fill[ocean] (\x+8,10) circle(8pt);\node[boxtitle,text=white] at (\x+8,10) {\n};\node[boxtitle,anchor=west] at (\x+21,10) {\title};}
\draw[ink!20] (98,1)--(98,72) (255,1)--(255,47);
\node[anchor=west,align=left] at (0,43) {Chinese MacBERT\\Pretrained encoder\\Scalar scoring head};
\node[anchor=west,align=left] at (108,43) {5,844,903 triplet groups\\One epoch\\182,654 updates};
\node[anchor=west,align=left] at (271,37) {Eight permutations per group\\Full-list nDCG, frozen reference};
\draw[ink,line width=2pt] (12,85)--(211,85);
\foreach \x in {34,50,...,194}\draw[ink!50] (\x,81)--(\x,89);
\draw[ocean,line width=2.4pt] (211,85) .. controls (248,85) and (234,60) .. (271,60)--(445,60);
\draw[slate,line width=1.6pt,dash pattern=on 5pt off 2pt] (211,85) .. controls (248,85) and (234,111) .. (271,111)--(445,111);
\foreach \y/\col in {60/ocean,111/slate}{\foreach \x in {279,302,...,428}\fill[white,draw=\col,line width=1pt] (\x,\y) circle(2.4pt);}
\foreach \x/\y/\id/\col in {211/85/0/ink,445/60/G/ocean,445/111/S/slate}{\fill[\col] (\x,\y) circle(10pt);\node[text=white] at (\x,\y) {$\theta_{\mathrm{\id}}$};}
\foreach \y in {0,5,10}{\filldraw[fill=fog,draw=ink] (1,85+\y)--(12,80+\y)--(23,85+\y)--(12,90+\y)--cycle;}
\node[anchor=east,boxtitle] at (221,107) {Shared checkpoint};
\node[anchor=west,boxtitle,text=slate] at (271,126) {Supervised control};
\node[anchor=west] at (271,139) {Gain-normalized targets};
\node[anchor=west,text=ocean] at (271,80) {Same batches in both runs};
\node[anchor=west,text=ocean] at (271,92) {3,338 updates each};
\node[sectiontag,anchor=west] at (0,128) {CONTINUATION DATA};
\fill[ocean] (0,140) rectangle (157.5,147);\fill[ink!45] (159,140) rectangle (210,147);
\node[anchor=west] at (0,157) {10,013 identity groups};\node[anchor=east] at (210,157) {3,338 type groups};
\node[anchor=west] at (271,157) {Total: 13,351 groups $\cdot$ 51,583 pairs};
\fill[fog] (0,171) rectangle (460,201);
\node[sectiontag,anchor=west] at (9,186) {EVALUATION};
\node at (135,186) {$\theta_0\quad\theta_{\mathrm{G}}\quad\theta_{\mathrm{S}}$};
\draw[lineflow] (175,186)--(201,186);\node[anchor=west] at (212,186) {Same 4,003 pairs $\cdot$ maximum length 256 tokens};
\end{tikzpicture}
\caption{Semantic Relevance Training Pipeline. Both branches start from the same listwise checkpoint ($\theta_0$). GRPO ($\theta_{\mathrm{G}}$) and supervised continuation ($\theta_{\mathrm{S}}$) differ in objective while holding group exposure and update count fixed.}\label{fig:training}
\end{figure}
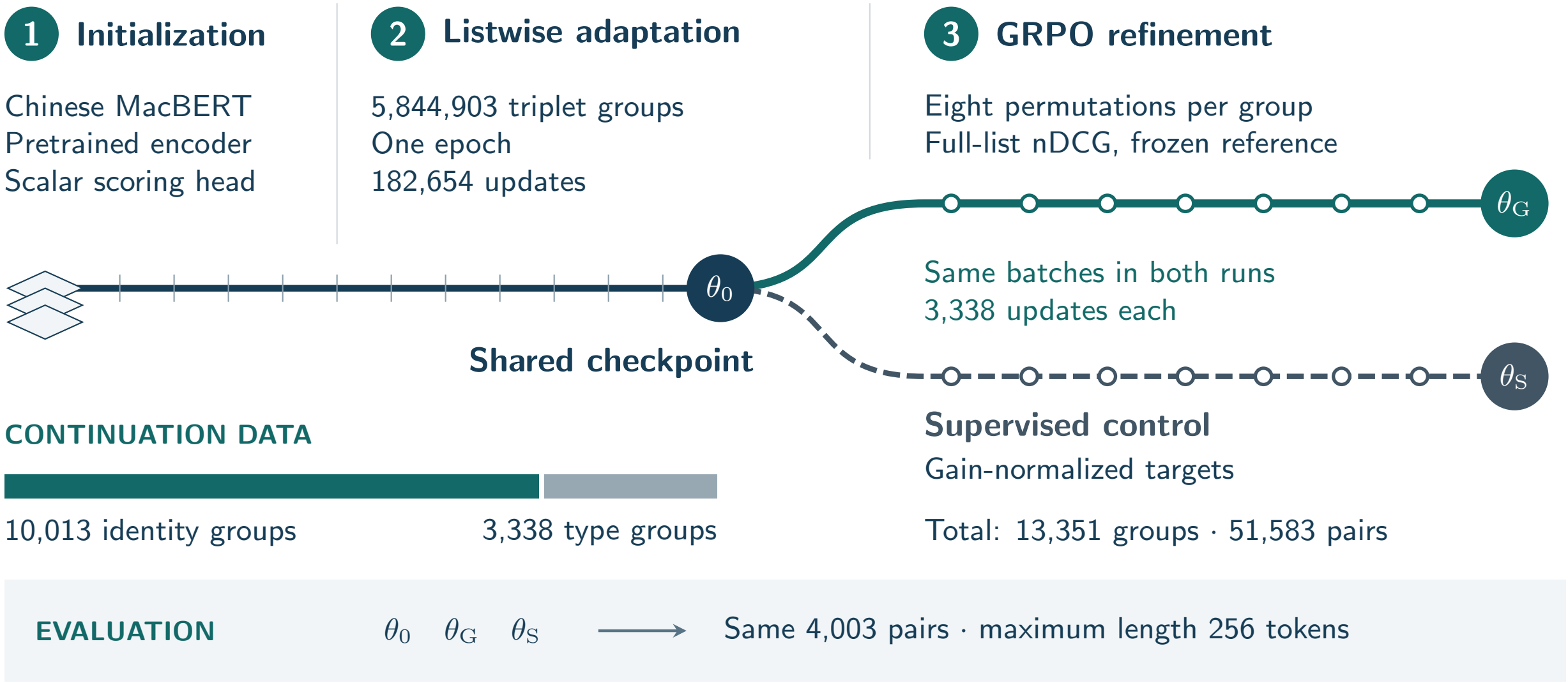

\head{Formation of training groups} An initial training record links a request to a positive product and a contrasting product. Of 5,845,184 source groups, the training loader used 5,844,903 and skipped 281. A complete pass used batches of 32 groups and a learning rate of $2\times10^{-5}$. The final checkpoint at update 182,654 provides the common starting point in Figure~\ref{fig:training}. The initial ranker has 12 encoder layers with 12 attention heads per layer and a hidden dimension of 768.

\head{Graded lists} The continuation set has 10,013 groups with identity-level supervision and 3,338 with type-level supervision, giving 51,583 pairs across 13,351 requests. The two types carry weights 1 and 0.35. Each input consists of the request and candidate title encoded together. Within a minibatch the collator pads the candidate dimension to the longest list and masks the extra positions before normalization. This preserves the probability mass of real candidates when lists of different lengths share a batch.

For example, let a group contain grades $(2,1,0)$. The gain vector is $(3,1,0)$ and the normalized target is $(.75,.25,0)$. Appending two masked entries should leave the loss and all three gradients unchanged. An unmasked padding logit of zero would instead contribute one unit to the softmax denominator. This matters for short lists because the error depends on the other lists in the batch.

\head{Optimization settings} Both continuations use seed 20261023, full precision, a maximum sequence length of 256, a batch of eight groups, and a learning rate of $5\times10^{-6}$. All model parameters are trainable and dropout is disabled. Each branch makes two updates per batch, for 3,338 updates and 26,702 group presentations. GRPO samples eight complete permutations once per group at temperature one, yielding 106,808 sampled actions. The second update reuses those actions. The clipping radius is 0.2 and the KL weight is 0.02. The final checkpoints enter the paired analysis.

\head{A diagnostic for reward saturation} Let $p$ be the probability that a two-item ordering places the higher grade first. With independent sampling and two distinct rewards, the probability of observing variation in eight draws is
\begin{equation}\label{eq:rollout}
 1-p^8-(1-p)^8.
\end{equation}
This probability is about 99.2\% at $p=.5$ and 7.7\% at $p=.99$. Equal grades make it zero for every $p$. For longer lists, if $p_c$ denotes the total probability of permutations in reward class $c$, the same argument gives $1-\sum_c p_c^8$. This calculation separates the role of the grade distribution from the concentration of the sampling policy. It motivates grouping training diagnostics by the number of distinct grades and the probability of the modal reward.

\subsection{Attribute Schema and Knowledge-Guided Constraints}\label{sec:schema}
The category catalog, maintained in a brand knowledge base, associates a product type with a set of admissible fields. For example, a breaker template can include poles and rated current, and a contactor template can specify auxiliary contacts. A new catalog entry makes a field available for comparison. Its use in a rule depends on the product type, the applicable strategy and the buyer's stated requirements.

\begin{table}[htbp]\compacttable
\caption{Attribute Type Definitions. Examples illustrate the semantics of the nine schema types. Actual operators are selected by the applicable rule.}\label{tab:types}
\begin{tabular}{@{}l>{\raggedright\arraybackslash}p{101pt}>{\raggedright\arraybackslash}p{212pt}@{}}\toprule
Schema type & Example & Comparison semantics \\ \midrule
\texttt{TEXT} & Manufacturer & Resolve registered aliases before equality.\\
\texttt{NUMBER} & Pole count & Compare numeric values in a common field.\\
\texttt{MEASURE} & 220 V, 0.22 kV & Check dimensions, convert units and apply the field tolerance.\\
\texttt{ENUM} & AC, DC & Compare canonical symbols.\\
\texttt{MULTI\_ENUM} & Mounting options & Check membership or the required subset.\\
\texttt{ORDERED\_ENUM} & Grade in a standard & Apply the order defined by that standard.\\
\texttt{BOOLEAN} & Shielding present & Distinguish explicit false from an absent field.\\
\texttt{PATTERN} & Part identifier & Preserve significant prefixes and suffixes.\\
\texttt{COMPOSITE} & Thread and length & Compare constituent fields with their own types.\\ \bottomrule
\end{tabular}
\end{table}

\head{Typed equivalence} For a request interval $[l,u]$ and a selected value $v$, let $T$ convert $v$ into the request's unit. Given an authorized tolerance $\tau$, the numerical test is $l-\tau\le T(v)\le u+\tau$. The test presupposes a known conversion and a compatible dimension. For an AC 220 V request and a DC 0.22 kV product, the equality $T(.22)=220$ resolves the magnitude. The current-type field supplies a separate contradiction. Collapsing both fields into a single number would discard that distinction.

\head{Identity and evidence scope} A manufacturer alias can be resolved across languages, as in the Chinese and English names for Mitsubishi. An alphanumeric suffix is more delicate. A catalogue entry that lists a series prefix supports a family association. An exact model comparison additionally requires evidence that the suffix belongs to the purchasable option. The trace records the original span along with the normalized value so that a token removed upstream can be distinguished from a disagreement between two complete codes.

\subsection{CEL-based Rule Engine Implementation}\label{sec:cel}
\head{Compilation boundary} Rule preparation resolves each property reference against the schema and binds a type-specific comparison operator. It assigns a Boolean variable to each check in declaration order. A compiled program combines these variables for one strategy. Rule selection, comparisons and cross-strategy aggregation remain explicit stages, which allows a replay to vary one stage at a time.

\begin{table}[htbp]\compacttable
\caption{Constraint Evaluation Policies. The entries describe predicate behavior under a representative equality check and the engine's missing-value policy.}\label{tab:policies}
\begin{tabular}{@{}>{\raggedright\arraybackslash}p{96pt}>{\raggedright\arraybackslash}p{85pt}>{\raggedright\arraybackslash}p{100pt}>{\raggedright\arraybackslash}p{146pt}@{}}\toprule
Constraint & Agreement & Confirmed conflict & Missing field \\ \midrule
Required & Pass & Fail & Fail, skip or mark unknown according to policy.\\
Optional & Pass & Fail comparison & Skip and retain the missing-field reason.\\
No conflict & Pass & Veto & Allow the check to pass with no observed conflict.\\ \bottomrule
\end{tabular}
\end{table}

\head{A compiled breaker strategy} Consider a strategy with required brand and model, optional pole count and a veto on conflicting current. The compiler emits a conjunction of the four predicate variables. The final variable names the result of a negative constraint and is true when that constraint permits the offer.
\begin{center}\small\ttfamily
required\_0 \&\& required\_1 \&\& optional\_0 \&\& negative\_0
\end{center}
An offer with the requested brand, model and current but an absent pole count produces four true values. Its pole check still records \texttt{MISSING}. With a 3P offer for a 2P request, the third input becomes false. With a 32 A offer for a 63 A request, the fourth becomes false. An upstream alias error can instead set the first input to false while every technical parameter agrees. All three failures share the same final Boolean output, yet they call for different evidence during calibration.

\head{From six engine states to three evidence states} The engine records \texttt{MATCH}, \texttt{WEAK\_MATCH}, \texttt{UNKNOWN}, \texttt{CONFLICT}, \texttt{FAIL} and \texttt{MISSING}. The evidence adapter first inspects the cause. A match based on an observed equivalent value supplies support. A skip caused by missing data remains unresolved even when the enclosing strategy passes. A weak match requires review of its scope. A failure supplies a contradiction only when the recorded comparison establishes incompatible values for the same requirement. This rule prevents the policy for missing data from silently changing the definition of a conflict.

\head{Replay consistency} The engine selects a compiled snapshot at the beginning of a request. A trace links the rule revision, the triggering condition, the operators, the input values and the strategy decision. Replaying the stored structured values under a second revision tests a rule change. Re-extracting the same source pair tests how the input representation affects that change. Figure~\ref{fig:attribution} uses the latter design.

\subsection{Reranking Algorithms and Theoretical Analysis}\label{sec:algo}
Let $D$ be the input list in descending semantic order, with a deterministic tie order. Each flag has a requirement identifier, an evidence group and a cost. We resolve repeated observations against the selected variant before forming $F_d$, the set of distinct, explicitly contradicted requirements for offer $d$. Each requirement in $F_d$ maps to one group $h(i,d)$.

\begin{procedure}{alg:point}{Reliability-Aware Reranking}{Full ranking}
\textbf{Input}\quad Ordered offers $D$, scores $s$, flags $F$, costs $w$, group rates $\hat r$ and scale $\lambda$.
\stepcode{1}{\textbf{for each} $d\in D$ \textbf{do}}
\stepcode{2}{\quad Initialize a sparse vector $x_d$ with default value zero.}
\stepcode{3}{\quad \textbf{for each} $i\in F_d$ \textbf{do}}
\stepcode{4}{\qquad $h\gets h(i,d)$, \quad $x_{dh}\gets x_{dh}+w_i$.}
\stepcode{5}{\quad $u_d\gets s_d-\lambda\sum_{h\in\mathrm{supp}(x_d)}x_{dh}\hat r_h$.}
\stepcode{6}{$D_{\mathrm{point}}\gets$ stable sort of $D$ by descending $u_d$.}
\stepcode{7}{\textbf{return} $D_{\mathrm{point}}$, adjusted scores $u$ and grouped weights $x$.}
\end{procedure}

\head{From point scores to a robust decision} Algorithm~\ref{alg:robust} takes the original order $D$ together with $x$ and $u$ from Algorithm~\ref{alg:point}. Using $D_{\mathrm{point}}$ as input would change the comparison whenever the point policy displaces the semantic leader. In the ambiguous voltage example of Section~\ref{sec:margin}, the shared brand flag cancels and the challenger leads by $.2\times.5-.08=.02$ at the point estimate. At the lower endpoint, its advantage falls to $.2\times.1-.08=-.06$. Keeping the original leader as the reference allows the robust policy to decline this swap.

\begin{procedure}{alg:robust}{Robust Reranking}{Leader selection}
\textbf{Input}\quad Original list $D$, $s$, $x$, $u$, intervals $[L_h,U_h]$ and scale $\lambda$.
\stepcode{1}{\textbf{if} $|D|<2$ \textbf{then return} $D$.}
\stepcode{2}{$a\gets D[1]$, \quad $b\gets\varnothing$, \quad $B\gets\sum_{h\in\mathrm{supp}(x_a)} x_{ah}L_h$.}
\stepcode{3}{\textbf{for each} $d$ after $a$ in the original order \textbf{do}}
\stepcode{4}{\quad $t\gets B$.}
\stepcode{5}{\quad \textbf{for each} $h\in\mathrm{supp}(x_d)$ \textbf{do}}
\stepcode{6}{\qquad $v\gets x_{ah}-x_{dh}$, \quad $e\gets L_h$ if $v\geq 0$, otherwise $U_h$.}
\stepcode{7}{\qquad $t\gets t-x_{ah}L_h+ve$.}
\stepcode{8}{\quad $m_{da}\gets s_d-s_a+\lambda t$.}
\stepcode{9}{\quad \textbf{if} $m_{da}>0$ and $(b=\varnothing\ \mathrm{or}\ u_d>u_b)$ \textbf{then} $b\gets d$.}
\stepcode{10}{\textbf{if} $b=\varnothing$ \textbf{then return} $D$.}
\stepcode{11}{\textbf{return} $b$ followed by all other offers in their original order.}
\end{procedure}

\head{Why the sparse update works} The accumulator $B$ is the minimum penalty difference against an offer with no flags. For any group absent from the challenger, its coefficient $x_{ah}$ is nonnegative and the minimizing endpoint remains $L_h$. For each present group, line 7 replaces exactly one contribution with its signed minimum. After the last replacement, $t$ is the minimum of $(x_a-x_d)^\top r$. This also covers a group present only in the challenger, whose initial contribution is zero. Scanning in input order and updating on strict improvement preserves the first occurrence of the largest adjusted score among certified offers.

\head{How much uncertainty cancels} Suppose the group intervals are symmetric around $\hat r_h$ with radius $\delta_h$. Relative to the point advantage $u_d-u_a$, the deduction for shared uncertainty is $\lambda\sum_h|x_{ah}-x_{dh}|\delta_h$. Allowing the two offers to vary independently would deduct $\lambda\sum_h(x_{ah}+x_{dh})\delta_h$. The difference between these deductions is
\begin{equation}\label{eq:cancel}
  2\lambda\sum_h\min(x_{ah},x_{dh})\delta_h.
\end{equation}
The identity follows from $x+y-|x-y|=2\min(x,y)$ for nonnegative $x,y$. Thus even unequal exposures can partially cancel. Two disjoint sets of flagged sources yield zero reduction. Sharing is justified when the two terms refer to the same calibration parameter. Two flags bearing the same field name can still belong to different groups if their evidence comes from different extractors or record types.

\head{Numerical verification} We compared Algorithm~\ref{alg:robust} with exact enumeration of the vertices of each interval box on 500 randomly generated lists using seed 20261218. Each list contained 1 to 12 items and 1 to 5 groups. Scores lay on a grid of width .05 between zero and one. Each coordinate was active independently with probability .5 and received an integer weight from 1 to 3 when active. Lower and upper endpoints came from grids of width .1 on $[0,.4]$ and $[.5,1]$, respectively. The point estimate was the midpoint and $\lambda$ ranged from 0 to .5 in steps of .1. Decimal arithmetic gave exact agreement on every margin and selected leader. Both procedures preserved the input multiset. The two voltage examples in Section~\ref{sec:margin} additionally test a change in the sign of the lower margin.

\subsection{Additional Experimental Results}\label{sec:more}
\head{Relevance models} Table~\ref{tab:external} summarizes archived development runs on the V4 pair collection. We include the BERT and MacBERT runs from the same reporting cycle as the 200K experiment, together with later checkpoints from the Qwen3 reranker family~\cite{qwen} trained with low-rank adaptation~\cite{lora}. The groups of rows retain the operating points recorded for those runs. The controlled continuation comparison in Table~\ref{tab:train} uses separately recomputed scores and a common threshold-selection procedure.

\begin{table}[htbp]\compacttable
\caption{Additional Relevance Model Results. Pair classification on V4 at historical operating points. The size suffix identifies the training run. The 25k row is an intermediate checkpoint of the 5M run.}\label{tab:external}
\begin{tabular}{@{}lrrr@{}}\toprule
Scorer & Accuracy (\%) & Precision (\%) & F1 (\%) \\ \midrule
BERT &64.60&63.46&77.10\\
MacBERT &69.10&69.10&77.71\\
Qwen3-Reranker-8B, LoRA 200K &77.74&76.94&83.13\\ \midrule
Qwen3-Reranker-8B, LoRA 5M, 25k &76.14&74.76&82.33\\
Qwen3-Reranker-8B, LoRA 5M, final &72.32&71.86&79.67\\ \bottomrule
\end{tabular}
\end{table}

The 200K and final 5M runs differ by 5.42 percentage points in accuracy. Within the 5M run alone, accuracy declined by 3.82 points from the intermediate checkpoint to the final one. The latter difference shows why training duration matters when interpreting a comparison across corpus sizes. The supervised and GRPO continuations in Figure~\ref{fig:training} hold the number of group presentations and updates fixed to isolate the objective more closely.

\head{Serving precision} We compared CPU reference logits with the exported ONNX model on all 4,003 pairs. FP32 export produced a maximum absolute error of $3.63\times10^{-5}$ after rounding up. With FP16 export, 3,984 pairs had an absolute error below .01 and the maximum was .01938. For the clipped linear mapping in Section~\ref{sec:replay}, an error of magnitude $e$ in the raw logit changes the normalized score by at most $e/33$. The largest observed logit error therefore corresponds to at most .00059 in normalized score. This conversion puts numerical differences and the .01 leader perturbation on a common scale.

\begin{table}[htbp]\compacttable
\caption{Computational Efficiency. Times in milliseconds. The first panel reports a 500-pair matching benchmark. The second panel summarizes client-side measurements on ten complete requests.}\label{tab:cost}
\begin{tabular}{@{}lrr@{}}\toprule
Measurement & Legacy engine & CEL-based engine \\ \midrule
Rule evaluation per pair, mean & 0.093 & 0.242 \\
Rule evaluation per pair, 95th percentile & 0.127 & 0.292 \\
Complete matching per pair, mean & 0.559 & 0.720 \\
Rule evaluation over 500 pairs &46.654&120.849\\
Complete matching over 500 pairs &279.648&359.887\\ \midrule
End-to-end request, mean &2,538.6&2,430.6\\
End-to-end request, median &2,430.6&2,345.2\\
End-to-end request, 95th percentile &3,258.3&2,895.1\\ \bottomrule
\end{tabular}
\end{table}

\head{Execution cost} The complete matching stage took an additional 80.239 ms over 500 pairs. Rule evaluation accounted for 74.195 ms of this difference, or 92.5\% (Table~\ref{tab:cost}). The ten client requests also included retrieval, enrichment and model inference. The lower mean over these requests therefore describes a separate workload. The paired module timings provide the more direct estimate of the additional cost of rule execution.

\subsection{Case Studies and Error Analysis}\label{sec:cases}
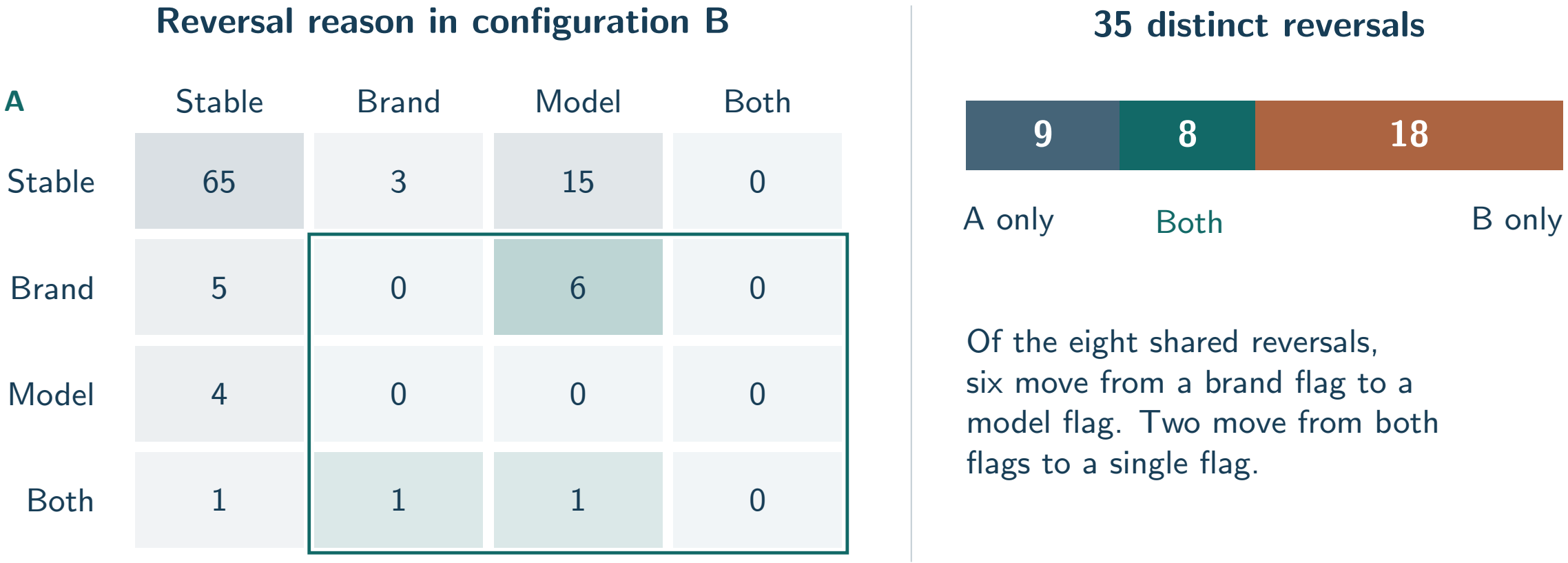
\begin{figure}[htbp]\centering
\begin{tikzpicture}[paper]
\node[boxtitle] at (151,5) {Reversal reason in configuration B};
\foreach \j/\name in {0/Stable,1/Brand,2/Model,3/Both}{\node at (90+49*\j,26){\name};\node[anchor=east] at (56,48+29*\j){\name};}
\node[sectiontag] at (34,26) {A};
\foreach \i/\j/\n/\c in {0/0/65/ink!16,0/1/3/ink!6,0/2/15/ink!13,0/3/0/fog,1/0/5/ink!8,1/1/0/fog,1/2/6/ocean!28,1/3/0/fog,2/0/4/ink!8,2/1/0/fog,2/2/0/fog,2/3/0/fog,3/0/1/ink!6,3/1/1/ocean!15,3/2/1/ocean!15,3/3/0/fog}{\fill[\c] (67+49*\j,35+29*\i) rectangle ++(46,26);\node at (90+49*\j,48+29*\i){\n};}
\draw[draw=ocean,line width=.9pt] (114.5,62.5) rectangle (261.5,149.5);
\draw[ink!25] (279,0)--(279,152);
\node[boxtitle] at (374,5) {35 distinct reversals};
\fill[ink!80] (294,26) rectangle (336,45);\fill[ocean] (336,26) rectangle (373,45);\fill[copper!85] (373,26) rectangle (457,45);
\foreach \x/\n in {315/9,354.5/8,415/18}{\node[text=white,font=\sffamily\bfseries\small] at (\x,35){\n};}
\node[anchor=west] at (293,59){A only};\node[text=ocean] at (355,59){Both};\node[anchor=east] at (457,59){B only};
\node[anchor=west,align=left] at (294,109){Of the eight shared reversals,\\six move from a brand flag to a\\model flag. Two move from both\\flags to a single flag.};
\end{tikzpicture}
\caption{Attribute Extraction Error Analysis. Each cell counts paired inputs by the recorded reason for a migration reversal. Stable denotes unchanged exact-match decisions within one configuration. The outlined block contains all shared reversals.}\label{fig:attribution}
\end{figure}

\head{Identical inputs, different causes} We joined the two extractions by case identifier and verified equality of all 100 original request--product payloads. Within each extraction we classified a migration reversal by the recorded brand or model mismatch. The first configuration produced 11 brand-only, four model-only and two joint discrepancies. The second produced four brand-only and 22 model-only discrepancies. Figure~\ref{fig:attribution} cross-tabulates these assignments on the same inputs.

Of the 18 reversals unique to B, 14 arise on pairs that both engines classified as negative under A. Their old-engine decision becomes positive under B while the migrated decision stays negative. The other four were positive under both engines in A. An apparent increase in migration reversals can thus arise from a changed baseline. This distinction explains why we preserve both engine outputs for each extraction.

\head{Boundary cases} The separate suite of 15 targeted examples contains six expected matches and nine expected nonmatches. The legacy rules recover three of the six expected matches and reject six of the nine nonmatches. The migrated rules recover two and reject the same six. A single contactor record accounts for the difference. The request and offer both list LC1D09 and DC 24 V, yet the migrated strategy returns a negative decision. This record provides a regression test for a policy change that is easy to miss in aggregate coverage.

\head{Compatibility and identity} Both engines accept the 15AK nozzle for the 15AK torch in Table~\ref{tab:typed}. A brand check and an identifier check both succeed. The product noun identifies a different object of purchase. A reviewer can therefore reject the offer at the category level while preserving the positive evidence on the identifier. Treating this outcome as a model-code error would distort the estimated reliability of that comparator.

\head{Absent and conflicting evidence} In the weak-positive replay at least one side lacks a brand in 38 of the 100 pairs, and at least one side lacks a model in 48. The counts can overlap. The breaker with an omitted current rating illustrates a related ambiguity. Its boundary label allows a match under a permissive policy, but a buyer who explicitly requires 63 A still needs evidence of that rating. We keep the business match label and the independently verified purchase outcome in separate fields.

\subsection{Evaluation and Annotation Protocol}\label{sec:protocol}
\head{JEV-based end-to-end evaluation} The historical replay uses JEV~\cite{li2026jevjudge} to evaluate GBS, with human spot checks against the original requests and product evidence. Section~\ref{sec:replay} specifies the bidirectional comparison, unresolved outcomes and aggregation. Table~\ref{tab:judge} reports the automated results. The human checks assess judgment quality; the annotation procedure below supports the subsequent fixed-candidate study.

\head{Sampling and blinding} After a stable period of production operation, we will freeze candidate membership, semantic scores, extractor version and rule snapshot for a new window of procurement lines. Requests sharing a template will stay in the same split. We will use separate calibration, development and test requests. A pilot drawn from the earlier replay contains 99 comparable requests and 1,362 unique request--product pairs from the union of the two top-ten lists. The first ten requests will serve to refine the instructions. The remaining 89 will support a second pass with the instructions frozen.

\head{Annotation unit} Two reviewers independently examine the original line and the offer, including the selected option. They see neither the system identity nor the original rank. Each reviewer first identifies the requested product type, mandatory requirements and acceptable ranges. For every requirement the reviewer records the relevant source, a decisive text span, the normalized value and one of three outcomes. A family-level mention without a selected value remains unresolved. Reviewers mark suspected extraction errors separately. An adjudicator resolves disagreement and preserves the original judgments and the reason for each revision.

\head{From attributes to eligibility} Grade 2 denotes an offer in the correct category with support for all mandatory requirements. Grade 1 identifies a plausible offer requiring verification. Grade 0 covers an incompatible category or an explicit mandatory violation. We record the latter two reasons separately. A proposed substitute requires explicit authorization under the procurement policy. When the pool contains no verified eligible product, we report the request in a separate stratum.

\head{Paired outcomes} Let $Y(q,d)$ indicate verified eligibility, $V(q,d)$ a mandatory conflict and $U(q,d)$ insufficient evidence. Write $T$ and $T_0$ for the intervention and baseline winners and set $Y(q,\varnothing)=0$. Suppressing $q$, the net change in eligible first offers over all requests is
\begin{equation}
 \Delta_Y=\Pr[Y(T)=1,Y(T_0)=0]-\Pr[Y(T)=0,Y(T_0)=1].
\end{equation}
The first term counts recoveries and the second counts losses. We will report both terms together with conflict, unknown, wrong-category and empty outcomes. For conflict incidence among returned offers, the denominator is the number of nonempty returns. Estimates will be paired by request and uncertainty intervals clustered by procurement template.

\head{Controls and ablations} Each method receives the same candidates. The comparison includes semantic ranking, hard exclusion, fixed penalties, source-specific weighting and conservative promotion. Hard exclusion can abstain when every item conflicts. We will report natural coverage first and then match coverage using abstention thresholds selected on development data. Keeping costs and flags fixed while replacing grouped confirmation rates with a pooled rate isolates the contribution of provenance. Setting every rate to one removes the reliability adjustment. Finally, repeating the comparison with reviewer-corrected attributes separates the effect of extraction from the choice of ranking policy.

\end{document}